\documentclass[letterpaper,10pt,conference]{ieeeconf}
\usepackage[T1]{fontenc}
\usepackage{amsmath,amssymb,bm,mathtools}
\usepackage{graphicx,float}
\usepackage{placeins}
\usepackage{booktabs,array,multirow}
\usepackage{cite,xcolor,url,microtype,balance}
\usepackage[hidelinks]{hyperref}
\definecolor{ModelBlue}{RGB}{18,105,145}
\definecolor{ModelGreen}{RGB}{28,137,96}
\definecolor{ModelOrange}{RGB}{214,112,36}
\definecolor{ModelLight}{RGB}{242,247,250}
\definecolor{ProblemBackground}{RGB}{16,24,28}
\definecolor{SharkLoading}{HTML}{405750}
\definecolor{SharkUnloading}{HTML}{D55E00}
\newcommand{\vect}[1]{\bm{#1}}
\newcommand{\trans}{^{\mathsf T}}
\newcommand{\R}{\mathbb{R}}
\newcommand{\diag}{\operatorname{diag}}

\newcommand{\projecturl}{\nolinkurl{https://shark-kinematics.pages.dev/}}
\graphicspath{{figures/}}
\title{\begin{minipage}[c]{0.91\textwidth}\centering
SHARK: \textbf{S}hape- and \textbf{H}istory-\textbf{A}ware \textbf{R}educed-Order \textbf{K}inematics\\
with Residual Transport for a Spiral Continuum Robot
\end{minipage}}

\author{Saood Ahmad, Ke Wu, Fares Abu-Dakka, and Abdalla Swikir%
\thanks{This work has been submitted to the IEEE for possible publication. Copyright may be transferred without notice, after which this version may no longer be accessible.}}

\begin{document}
\maketitle

\begin{abstract}
Tendon-driven continuum robots offer flexible motion, but
nonuniform bending and hysteresis complicate shape prediction
and motion planning. We present SHARK, a shape- and history-aware
reduced-order kinematic model for the planar, 24-joint SpiRob.
The model combines one elastic bending pattern with six
cable-neutral redistribution patterns that adjust bending along
the body. Their seven amplitudes depend on cable motion and
retained history, while residual transport preserves value
continuity at same-side loading--unloading reversals. SHARK also
supports inverse planning from the current robot state and memory.
Segment-wise cross-validation used for model selection gives
$6.64\,\mathrm{mm}$ tip RMSE and $5.36\,\mathrm{mm}$ body RMSE.
Comparisons of saved model trajectories with video-extracted
motion across twelve hardware records give
$7.90$--$15.07\,\mathrm{mm}$ tip RMSE and
$10.00$--$22.12\,\mathrm{mm}$ body RMSE.
Online operation uses encoder feedback, with recorded video
used afterward for motion evaluation.
\end{abstract}

\section{Introduction}
\label{sec:introduction}

\begin{figure}[!t]
 \centering
 \includegraphics[width=0.9\columnwidth]{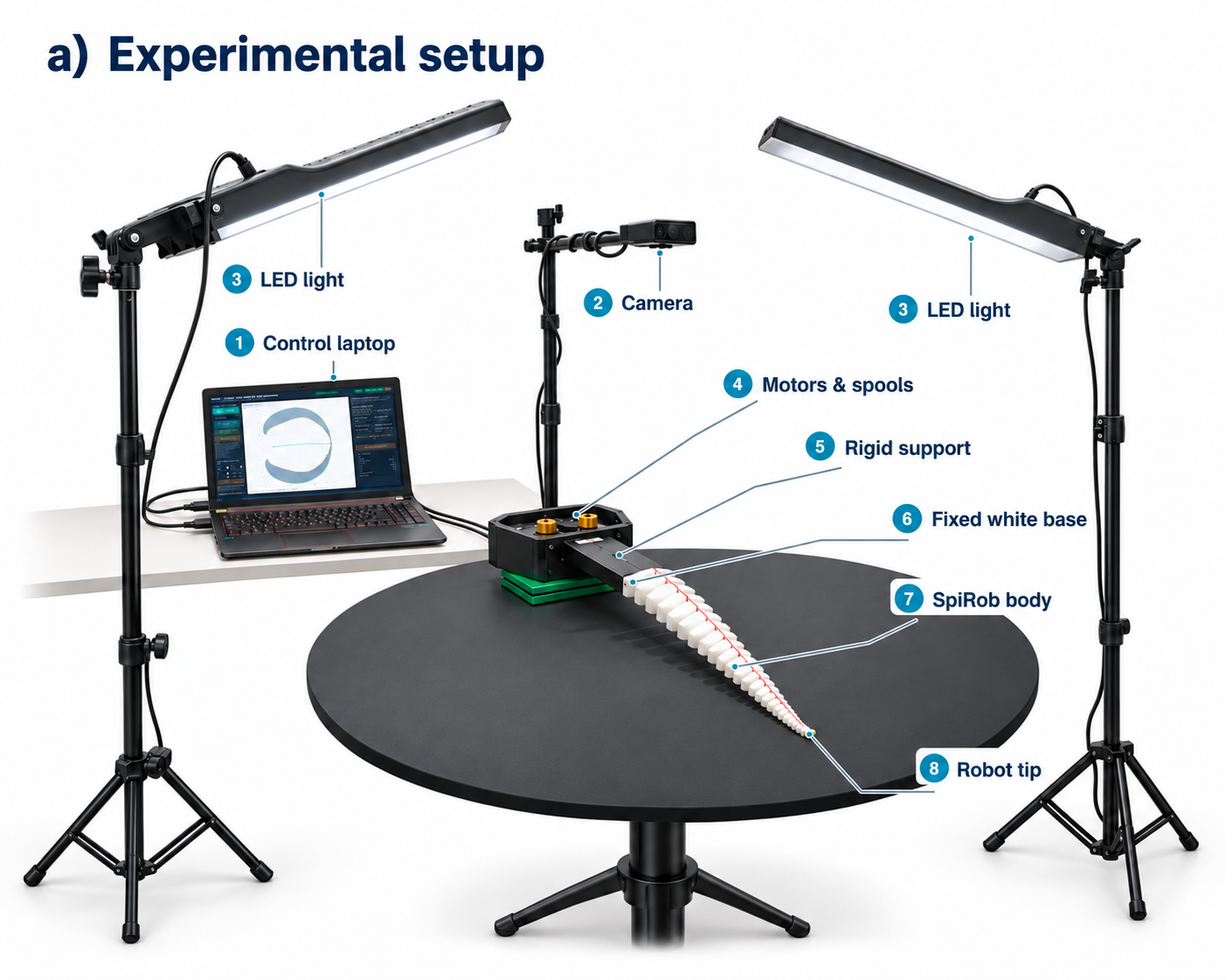}
 \par\smallskip
 \input{sections/figure1b}
 \caption{(a) Experimental setup. (b) Loading and unloading produce different
 tip positions at nearly equal cable displacements
 ($135.3/134.9\,\mathrm{mm}$).}
 \label{fig:robot}
\end{figure}

Continuum robots achieve distributed bending with few actuators, yet their
shape depends on geometry, tendon routing, and material response
\cite{webster2010design,rucker2011statics}. In tendon-driven continuum robots
(TDCRs), geometry and elasticity shape the bending response, while friction,
backlash, and slack can introduce history dependence: the same actuation
can produce different shapes depending on prior motion
\cite{kato2016tendon,yu2018hysteresis,wang2024neural}. SpiRob illustrates both
challenges: its progressively smaller ribs support a logarithmic-spiral curl
\cite{wang2025spirobs}, while loading and unloading follow different shape
paths (Fig.~\ref{fig:robot}). Target-reaching kinematics must retain both
nonuniform shape and the history by which it is reached.

SHARK reconstructs 24 joint angles $\vect q_k\in\R^{24}$ from fixed
bending patterns and history-dependent amplitudes. Mechanics structures
the patterns; the amplitude law captures combined elasticity, friction,
and slack without identifying each physical coefficient.
SHARK combines a mechanics-guided shape basis with branch-dependent
amplitude prediction and reversal-anchored residual transport, enabling
forward prediction and inverse planning from the current robot state and memory.
We report complete-segment model selection, right/left robot programs,
and target-reaching records, with an interactive companion for exploration.

\section{Related Work}
\label{sec:related_work}

\textbf{Mechanics and reduced shape representations.}
TDCR models separate shape representation from actuation and mechanics
\cite{rao2021benchmark}. Constant-curvature maps \cite{webster2010design}
and tendon/Cosserat models
\cite{camarillo2008mechanics,rucker2011statics,renda2018discrete}
offer different levels of mechanical detail. Reduced representations
\cite{sadati2023overview} include modal kinematics
\cite{chirikjian1994modal}, polynomial curvature
\cite{dellasantina2020polynomial}, finite-element reduction
\cite{goury2018fast}, and state-dependent strain bases
\cite{mathew2025reduced}.

\textbf{Hysteresis and actuation history.}
Prior models describe tendon-tension propagation \cite{kato2016tendon},
Bouc--Wen memory \cite{yu2018hysteresis}, and switched
Prandtl--Ishlinskii operators \cite{yue2025extended}.
Neural methods use input histories \cite{wang2024neural} or predict
full point clouds \cite{cho2024accounting}.
SHARK combines a mechanics-guided shape basis with a reduced-coordinate
residual stored at reversal, which joins branch predictions continuously
and decays with cable travel.

\textbf{Inverse planning and SpiRob models.}
Related approaches include inverse kinematic control
\cite{renda2022geometrically} and actuator-space path optimization
\cite{qiu2025actuator}. SpiRob studies examine morphology
\cite{wang2025spirobs}, motor--winch--robot dynamics
\cite{alsarraj2025unified}, and simulated Jacobian compensation
\cite{datta2026morphology}. SHARK evaluates candidate cable plans from
copies of the retained model state and updates that state using encoder
feedback during execution.

\section{Robot Design and Problem Formulation}
\label{sec:robot_problem}

\subsection{Robot Architecture}

\begin{figure}[!t]
 \centering
 \includegraphics[width=0.90\columnwidth]{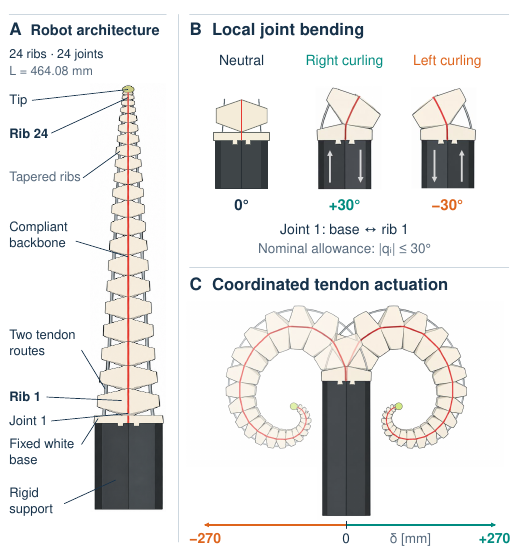}
 \caption{Robot design: (A) 24 tapered ribs and the fixed base;
 (B) nominal local bending allowance; (C) coupled tendon travel for right
 and left curling. The drawing's $\delta$ denotes $\delta^{\mathrm{cmd}}$.}
 \label{fig:robot_design}
\end{figure}

SpiRob comprises 24 tapered ribs, a compliant backbone, and two antagonistic
tendons (Fig.~\ref{fig:robot_design}). There are 24 joints: one between the
fixed base and rib 1, followed by 23 inter-rib joints. The tapered ribs follow
a discretized logarithmic-spiral design~\cite{wang2025spirobs}; decreasing
size and spacing permit tighter bending near the tip.
Table~\ref{tab:robot_geometry} gives the nominal geometry and limits.

\begin{table}[t]
 \caption{Kinematically relevant design and actuation settings.}
 \label{tab:robot_geometry}
 \centering\small
 \begin{tabular}{@{}ll@{}}
 \toprule
 Parameter & Value\\
 \midrule
 Ribs / joints / tendons & $24$ / $24$ / $2$\\
 Body length $L$ & $464.08\,\mathrm{mm}$\\
 Rib width (base / tip) & $83.70/10.00\,\mathrm{mm}$\\
 Nominal joint allowance & $\pm30^\circ$\\
 Signed differential command & $[-270,270]\,\mathrm{mm}$\\
 \bottomrule
 \end{tabular}
\end{table}

\subsection{Coordinates and Coupled Actuation}

For canonical-side link orientations $\theta_{i,k}$, indexed base to tip, store
$q_{1,k}=\theta_{1,k}$ and
$q_{i,k}=\theta_{i,k}-\theta_{i-1,k}$ for $i=2,\ldots,24$.
Thus $\theta_{i,k}=\sum_{j=1}^i q_{j,k}$. The first angle is relative to the
fixed base axis. Angles are in radians; link lengths $l_i$ are in millimetres.

\textbf{Equal pull--release travel.}
The nonnegative quantities $u_{R,k}$ and $u_{L,k}$ are tendon-displacement
magnitudes relative to the starting reference, not accumulated travel.
One tendon is pulled while the other is released by the same amount:
\begin{equation}
 u_{R,k}=u_{L,k}=u_k.
\label{eq:equal_travel}
\end{equation}
The signed cable command and the model input used for planning are
\begin{equation}
 \delta_k^{\mathrm{cmd}}=\chi_k(u_{R,k}+u_{L,k}),\qquad
 d_k^{\mathrm{model}}=d_0+|\delta_k^{\mathrm{cmd}}|.
\label{eq:actuation8}
\end{equation}
Here $\chi_k=+1/-1$ selects right/left bending and is retained at zero.
A $270\,\mathrm{mm}$ command magnitude therefore corresponds to
$135\,\mathrm{mm}$ displacement per tendon.
The offset $d_0=0.3677\,\mathrm{mm}$ is the model input at the starting
condition.

During execution, signed relative encoder travel $\delta_k^{\mathrm{enc}}$
supplies $d_k^{\mathrm{model}}=d_0+\chi_k\delta_k^{\mathrm{enc}}$,
with range checks. The identification recording has a different encoder
reference: its recorded coordinate $a_k$ enters directly as
$d_k^{\mathrm{model}}=a_k$, without adding $d_0$.
Below, $d_k$ denotes the model input. Increasing $d_k$ means loading;
decreasing $d_k$ means unloading, on either bending side. Stops retain the
previous branch label.

\subsection{Problem Formulation}

Given the geometry, an initial state, and cable-actuation history, the
forward task is to predict the body shape and tip position. The inverse
task is to find a cable-command sequence that moves the tip toward a desired
target from the current state and memory. For a predicted joint shape
$\vect q_k$, fixed-length kinematics gives
\begin{equation}
\begin{aligned}
 \vect r_{i,k}&=\sum_{m=1}^{i}l_m
 [\chi_k\sin\theta_{m,k},\,\cos\theta_{m,k}]\trans,\\
 \vect r_{\mathrm{tip},k}&=\vect r_{24,k}.
\end{aligned}
 \label{eq:fk8}
\end{equation}
The base is at $(0,0)$, the straight robot points along $+y$, and $+x$
points right. Reflection through $\chi_k$ gives the opposite bending side.

\subsection{Shared Identification Recording}
\label{sec:shared_data}

\begin{figure}[t]
 \centering
 \includegraphics[width=59mm]{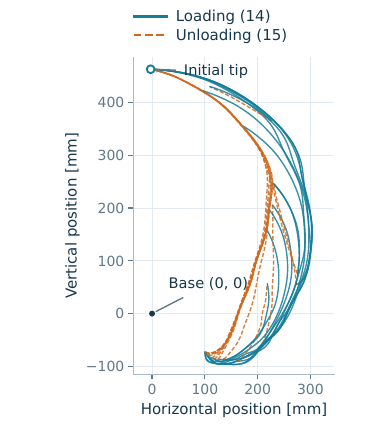}
 \caption{Shared identification motion: 14 loading and 15 unloading
 segments recorded on the right side, with a fixed base.}
 \label{fig:training_excitation}
\end{figure}

We use one $305.2\,\mathrm{s}$ recording to determine both the preliminary
candidate functions and SHARK. It contains 9147 synchronized frames at
$29.97\,\mathrm{Hz}$, including 8993 moving frames in 14 loading and
15 unloading segments. The recorded encoder coordinate spans
$0.014\leq a_k\leq269.477\,\mathrm{mm}$, with model input $d_k=a_k$.
Major sweeps and smaller reversals revisit cable positions
under different motion histories (Fig.~\ref{fig:training_excitation}).
The recorded tip and body shapes provide the common identification data;
SHARK uses no additional identification recording.

\suppressfloats[t]

\section{Preliminary Candidate Functions}
\label{sec:candidates}

We first determined the elastic bending pattern $\vect\psi_E$, then
explored different function families for its amplitude $\alpha$.
Using the shared identification recording (Section~\ref{sec:shared_data}),
we evaluated twelve candidate functions with the same scalar representation:
\begin{equation}
 \widehat{\vect q}_k
 =\vect q_0+\vect\psi_E\widehat\alpha_k,
 \qquad
 \widehat\alpha_k=f_{b_k}(\vect z_k).
 \label{eq:candidate_scalar}
\end{equation}
Here $\vect q_0$ is the reference shape, $\widehat{\vect q}_k$ is the
predicted 24-joint shape, and $\widehat\alpha_k$ is the amplitude of the fixed
pattern (Section~\ref{sec:proposed}). The candidate law $f_b$ uses inputs
$\vect z_k$ and branch $b\in\{L,U\}$ (loading/unloading).
The resulting prediction errors motivated a richer shape representation.

\subsection{Static and History-Dependent Amplitude Laws}

\textbf{Polynomials, Gaussian bases, and cubic splines.}
These candidates vary the nonlinear expression for the amplitude:
polynomials of degrees one to four, Gaussian radial basis functions (RBFs),
their combination with a cubic polynomial, and cubic splines.
Linear/quadratic models use the current and segment-start cable coordinates
and the measured segment-start tip coordinates. Cubic/quartic and
Gaussian--cubic models use the two recorded tendon coordinates and the
previous measured tip coordinates. Gaussian RBF/spline predictions instead
recursively supply the tip coordinates after initialization.
The Gaussian--cubic response is offset to match the reversal amplitude.

\textbf{Hysteresis and saturation laws.}
Prandtl--Ishlinskii (PI) combines play operators that retain earlier inputs
within a deadband; modified PI also includes saturation. Bouc--Wen uses
a nonlinear internal memory state, while exponential saturation describes
an approach to a limiting response. These scalar adaptations
draw on~\cite{yu2018hysteresis,yue2025extended}, rather than reproduce their
full robot models. The banks reset at each segment and the amplitude starts
from its measured reversal value. Response weights also depend on the
reversal cable coordinate and measured reversal tip position.

\textbf{NARX input history.}
The nonlinear autoregressive model with exogenous inputs (NARX) uses a cubic
function of cable travel since reversal, cable increments at lags
$0,1,3,10$, reversal cable/tip coordinates, and two previous predicted
amplitude increments. The increments are relative to the measured reversal
amplitude and are propagated recursively.

\subsection{Scalar-Model Study and Motivation for SHARK}

Table~\ref{tab:candidate_rmse} reports predictions with one complete
segment omitted when determining its prediction coefficients.
The candidates use the same Euclidean tip RMSE definition as SHARK,
but different history inputs, initialization, and reversal handling.
These are exploratory development results, not a controlled ranking.

\begin{table}[t]
 \centering
 \caption{Exploratory scalar-function tip RMSE [mm].}
 \label{tab:candidate_rmse}
 \setlength{\tabcolsep}{3.7pt}
 \begin{tabular}{lrrr}
  \toprule
  Function & Loading & Unloading & Combined\\
  \midrule
  Linear scalar
  & 129.44 & 77.14 & 106.63\\
  Quadratic polynomial
  & 136.63 & 89.03 & 115.39\\
  Cubic polynomial
  & 114.24 & 57.14 & 90.41\\
  Quartic polynomial
  & 114.79 & 54.57 & 89.97\\
  Gaussian RBF
  & 168.10 & 167.12 & 167.61\\
  Gaussian + cubic
  & 117.42 & 61.25 & 93.73\\
  Cubic spline
  & 424.92 & 138.48 & 316.43\\
  Prandtl--Ishlinskii
  & 128.79 & 73.14 & 104.82\\
  Modified PI
  & 132.02 & 77.94 & 108.49\\
  Bouc--Wen
  & 133.00 & 80.00 & 109.83\\
  Exponential saturation
  & 135.46 & 79.40 & 111.11\\
  NARX input history
  & 136.53 & 74.19 & 109.97\\
  \bottomrule
 \end{tabular}
\end{table}

Changing the scalar function changes the amount of bending, but the spatial
pattern remains fixed: bending cannot be independently redistributed along
the body. This limitation, together with the observed prediction errors,
motivates SHARK's additional bending patterns and their loading, unloading,
and reversal memory.

\section{SHARK: Physics-Informed Reduced Kinematics}
\label{sec:proposed}

\begin{figure*}[!t]
 \centering
 \includegraphics[width=\textwidth]{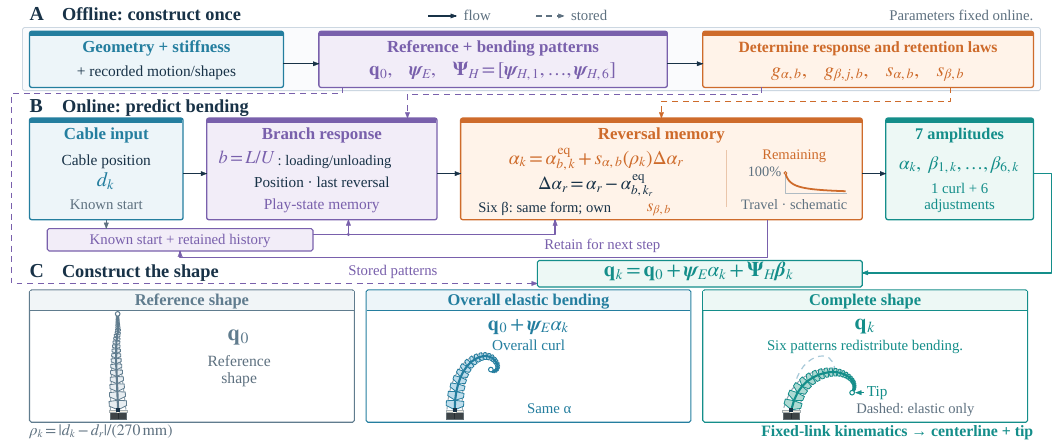}
 \caption{SHARK: stored bending patterns and motion history determine seven
 amplitudes that reconstruct the robot's shape. The diagram's $d_k$ is the
 model input, not the relative command.}
 \label{fig:spatial_decomposition}
\end{figure*}

SHARK separates where bending occurs from how it changes with cable
history. An elastic curl and six bending adjustments reconstruct the
complete configuration:
\begin{equation}
\begin{aligned}
 \underbrace{\vect q_k}_{\text{24 joint angles}}
 ={}&\underbrace{\vect q_0}_{\text{reference shape}}
 +\underbrace{\vect\psi_E\alpha_k}_{\text{overall elastic bending}}\\
 &+\underbrace{\sum_{j=1}^{6}\vect\psi_{H,j}\beta_{j,k}}
 _{\text{adjustments to bending along the body}}.
\end{aligned}
\label{eq:full_shape}
\end{equation}
Each $\vect\psi$ is a fixed 24-entry pattern; its multiplier sets the
current amount of bending. Thus
$\vect\Psi=[\vect\psi_E,\vect\psi_{H,1},\ldots,\vect\psi_{H,6}]$
and $\vect c_k=[\alpha_k,\beta_{1,k},\ldots,\beta_{6,k}]\trans$
give $\vect q_k=\vect q_0+\vect\Psi\vect c_k$.

\subsection{Reference Shape and Bending Patterns}

\textbf{Reference shape $\vect q_0$.}
The mean joint angles in the initial stationary recording define this
fixed baseline, including small departures from straight. Deployment
also initializes bending amounts and memory; $\vect q_0$ alone is not
the complete initial state.

\textbf{Elastic bending pattern $\vect\psi_E$.}
Joint $i$ has calculated bending stiffness $K_i$ and tendon moment arm
$d_{c,i}$, the distance giving the tendon's bending leverage. Define
$\vect K=\diag(K_1,\ldots,K_{24})$ and
$\vect d_c=[d_{c,1},\ldots,d_{c,24}]\trans$.
For a prescribed effective cable deformation $\alpha$, the ideal elastic
shape minimizes bending energy under the linearized cable constraint:
\begin{equation}
 \min_{\Delta\vect q}\tfrac12\Delta\vect q\trans\vect K\Delta\vect q
 \quad\text{subject to}\quad 2\vect d_c\trans\Delta\vect q=\alpha,
\label{eq:elastic_energy}
\end{equation}
where $\Delta\vect q=\vect q-\vect q_0$.
Its closed-form solution is
\begin{equation}
 \Delta\vect q=\vect\psi_E\alpha,\qquad
 \vect\psi_E=\frac{\vect K^{-1}\vect d_c}
 {2\vect d_c\trans\vect K^{-1}\vect d_c}.
\label{eq:psiE8}
\end{equation}
A softer joint or larger moment arm produces more bending. This pattern
is calculated once. Friction, stretch, and memory mean that effective
deformation $\alpha$ need not equal motor-side cable travel.

\textbf{Additional bending patterns $\vect\psi_{H,j}$.}
The general curl $\vect\psi_E\alpha$ cannot describe more bending near the
tip and less near the middle. To capture such redistribution, we extract
recurring differences between measured and elastic shapes:
\begin{equation}
\begin{aligned}
 \alpha_k^{\mathrm{obs}}&=2\vect d_c\trans
       (\vect q_k^{\mathrm{obs}}-\vect q_0),\\
 \vect e_k^\theta&=\vect C\big(\vect q_k^{\mathrm{obs}}-\vect q_0
       -\vect\psi_E\alpha_k^{\mathrm{obs}}\big).
\end{aligned}
\label{eq:shape_residual}
\end{equation}
Here $\mathrm{obs}$ denotes camera-derived geometry;
$C_{ij}=1$ for $j\leq i$ and zero otherwise converts joint angles to
link orientations. Thus $\vect e_k^\theta$ is the unexplained orientation
difference.

Singular-value decomposition groups these differences into dominant
patterns, with at most 120 samples per segment to balance long and short
motions. Projection and orthonormalization retain six orientation patterns
$\vect\phi_{H,j}$; consecutive orientation differences give their joint
patterns $\vect\psi_{H,j}$. They satisfy
\begin{equation}
 2\vect d_c\trans\vect\psi_E=1,\qquad
 2\vect d_c\trans\vect\psi_{H,j}=0\quad(j=1,\ldots,6).
\label{eq:neutrality}
\end{equation}
These adjustments are \emph{cable-neutral}: they redistribute bending
without changing the linearized cable coordinate, but can move the tip.
They are not extra joints or separately identified friction mechanisms
(Fig.~\ref{fig:spatial_decomposition}).

\subsection{Bending Amounts and Reversal Memory}

\textbf{Overall bending amount $\alpha_k$.}
This scalar, in millimetres, sets the elastic bending amount. Training values
come from \eqref{eq:shape_residual}; online, cable history gives
\begin{equation}
 \alpha_k=
 \underbrace{\alpha^{\mathrm{eq}}_{b,k}}_{\text{current branch response}}
 +\underbrace{s_{\alpha,b}(\rho_k)
 (\alpha_r-\alpha^{\mathrm{eq}}_{b,k_r})}_{\text{carried reversal effect}}.
\label{eq:alpha_full8}
\end{equation}
Here $b\in\{L,U\}$ means loading/unloading, not right/left. The first term
is the branch's preferred bending; the second carries part of the last
reversal's effect.

\textbf{Current branch response $\alpha^{\mathrm{eq}}_{b,k}$.}
The model uses two separate functions:
\begin{equation}
 \alpha^{\mathrm{eq}}_{b,k}=\begin{cases}
 g_{\alpha,L}(x_k,r_k,\vect h_k^L),&b=L,\\
 g_{\alpha,U}(x_k,r_k,\vect h_k^U),&b=U.
 \end{cases}
\label{eq:alpha_branch}
\end{equation}
Inputs $x_k=d_k/d_s$ and $r_k=d_r/d_s$, with $d_s=270\,\mathrm{mm}$,
are the normalized current and last-reversal cable coordinates.
Cartesian positions use bold $\vect r$. The history vectors are
\begin{equation}
 \vect h_k^L=[p^L_{1,k},\ldots,p^L_{8,k}]\trans,\qquad
 \vect h_k^U=[p^U_{1,k},\ldots,p^U_{16,k}]\trans.
\label{eq:history_banks}
\end{equation}
Each entry remembers motion through a different deadband width
$\epsilon_\ell^b$. Both banks update at every sample according to the
Prandtl--Ishlinskii play rule
\begin{equation}
 p^b_{\ell,k}=\max\big(x_k-\epsilon_\ell^b,
       \min(x_k+\epsilon_\ell^b,p^b_{\ell,k-1})\big).
\label{eq:play8}
\end{equation}
Each value stays inside its moving interval or follows the nearest edge,
remembering motion over different deadband widths; these are not past timestamps
\cite{kuhnen2003modeling,yue2025extended}. The $g$ maps combine current
motion, reversal position, and memory. Superscript $\mathrm{eq}$ means
this learned response, or \emph{attractor}, not a mechanical equilibrium solve.

\textbf{Remaining reversal fraction $s_{\alpha,b}(\rho_k)$.}
The transport function gives the fraction of the last reversal effect
remaining now:
\begin{equation}
 s_{\alpha,b}(\rho_k)=
 \frac{1}{1+(\rho_k/\tau_{\alpha,b})^{p_{\alpha,b}}},\qquad
 \rho_k=\frac{|d_k-d_r|}{270\,\mathrm{mm}}.
\label{eq:sa8}
\end{equation}
At reversal, $\rho_k=0$ and $s=1$; at $\rho_k=\tau_{\alpha,b}$,
$s=0.5$. Further travel makes $s$ approach zero.
Parameter $\tau$ sets half-retention travel and $p$ the decay profile.
Both remain fixed online; only travel and the retained fraction change.

\textbf{Difference stored at reversal.}
At direction-change sample $k_r$, the incoming amount $\alpha_r$ and
the new branch prediction $\alpha^{\mathrm{eq}}_{b,k_r}$ define
\begin{equation}
 \Delta\alpha_r=\underbrace{\alpha_r}_{\text{incoming value}}
 -\underbrace{\alpha^{\mathrm{eq}}_{b,k_r}}_{\text{new branch at reversal}}.
\label{eq:alpha_residual}
\end{equation}
This difference is stored once, not recomputed against the changing
response. At a same-side reversal it restores exactly $\alpha_r$, avoiding a value jump;
subsequently its contribution fades.

\textbf{Six shape-adjustment amounts $\beta_{j,k}$.}
Each signed $\beta_{j,k}$ weights one additional pattern. These amounts
are in radians under the orientation normalization above, with targets
$\beta_{j,k}^{\mathrm{obs}}=\vect\phi_{H,j}\trans\vect e_k^\theta$.
For every $j=1,\ldots,6$, the complete update is
\begin{equation}
\begin{aligned}
 \beta_{j,k}={}&\underbrace{\beta^{\mathrm{eq}}_{j,b,k}}
 _{\text{current branch response}}\\
 &+\underbrace{s_{\beta,b}(\rho_k)}_{\text{remaining fraction}}
 \underbrace{(\beta_{j,r}-\beta^{\mathrm{eq}}_{j,b,k_r})}
 _{\text{difference stored at reversal}}.
\end{aligned}
\label{eq:beta_full8}
\end{equation}
As for $\alpha$, the branch response is
$\beta^{\mathrm{eq}}_{j,b,k}=g_{\beta,j,b}(x_k,r_k,\vect h_k^b)$
for $b\in\{L,U\}$, with retained fraction
\begin{equation}
 s_{\beta,b}(\rho_k)=
 \frac{1}{1+(\rho_k/\tau_{\beta,b})^{p_{\beta,b}}}.
\label{eq:sb8}
\end{equation}
The six amounts share this fraction, with individual responses and differences
$\Delta\beta_{j,r}=\beta_{j,r}-\beta^{\mathrm{eq}}_{j,b,k_r}$.

\textbf{Starting state.}
A snapshot supplies base, tip, and body geometry; starting motor readings
define encoder zero. The snapshot does not replace model amplitudes or memory.
Fresh initialization loads the stored conditioned state; continuation retains
history. Stored position, amplitudes, and play states are averaged over three
identification starts, with loading branch and $d_r=d_0=0.3677\,\mathrm{mm}$.
The initial residual subtracts the loading response from the stored amplitudes.

\textbf{Motion and reversal update.}
Each input updates both play banks using \eqref{eq:play8}. At a branch
change, set $d_r=d_{k-1}$ and $\vect c_r=\vect c_{k-1}$. Evaluate the new
branch at $d_r$ using the updated memory and subtract this response from
$\vect c_r$ to store the residual. Equations~\eqref{eq:alpha_full8} and
\eqref{eq:beta_full8} then give the current amplitudes. State $\vect\eta_k$
retains amplitudes, play banks, branch, position, and reversal data.

Both planning and execution switch branches at the retained cable
position before advancing. At that unchanged position, the retention
fractions equal one, so the amplitudes do not jump. Stops retain the state.
This gives same-side value continuity ($C^0$), not differentiability at
reversal.

\subsection{Inverse Planning and Tip Workspace}

For target $\vect r_d$, each candidate replays cable waypoints on a
separate copy of the current state. Equations~\eqref{eq:full_shape} and
\eqref{eq:fk8} give its shape and tip; trials never overwrite retained
memory. A command sequence
$\mathcal D=\{\delta_0^{\mathrm{cmd}},\ldots,\delta_N^{\mathrm{cmd}}\}$ receives score
\begin{equation}
\begin{aligned}
 J(\mathcal D)={}&\|\widehat{\vect r}_{\mathrm{tip},N}(\mathcal D)
                    -\vect r_d\|_2\\
 &+\lambda_T\sum_{n=1}^{N}|\delta_n^{\mathrm{cmd}}-\delta_{n-1}^{\mathrm{cmd}}|
   +\lambda_RN_{\mathrm{rev}}.
\end{aligned}
\label{eq:ik_score8}
\end{equation}
The terms penalize final tip mismatch, cable travel, and reversals, with
$\lambda_T=0.0015$ and
$\lambda_R=0.12\,\mathrm{mm}$. The selected plan minimizes this score
over the sampled candidates, using $2\,\mathrm{mm}$ steps and
$|\delta_n^{\mathrm{cmd}}|\leq270\,\mathrm{mm}$.
The command limit gives $d=270.3677\,\mathrm{mm}$, about
$0.89\,\mathrm{mm}$ beyond the observed range.
Hardware execution additionally uses configured model-geometry checks,
endpoint tolerance, and motor safety controls. Nominal design allowance
and software acceptance settings are distinct. A side change returns
through the near-straight condition before initializing opposite-side memory.

\begin{figure}[!t]
 \centering
 \includegraphics[width=0.82\columnwidth]{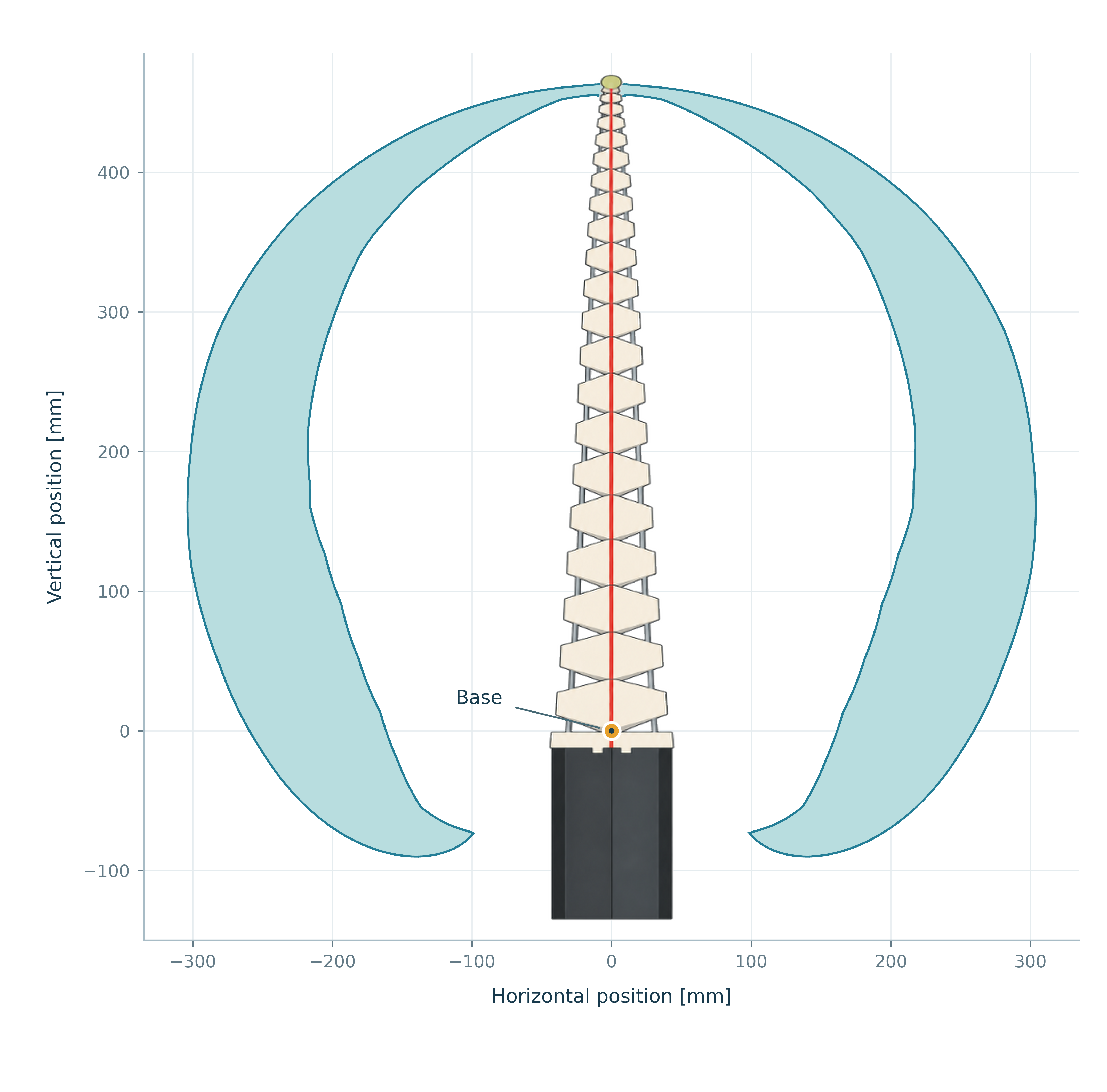}
 \caption{Model-predicted tip workspace, shown upright with a fixed base.
 The shaded envelope comes from conditioned loading--reversal--unloading
 rollouts and cable-swap symmetry, not dense experimental measurements.}
 \label{fig:workspace8}
\end{figure}

Varying reversal and terminal cable positions produces a tip surface even
though the instantaneous command is scalar. The sampled envelope in
Fig.~\ref{fig:workspace8} has area $0.04376\,\mathrm{m}^2$ on the recorded
side and $0.08751\,\mathrm{m}^2$ bilaterally. Reachability from a particular
retained history need not fill this reference envelope.

\begin{center}
\setlength{\fboxsep}{5pt}
\fcolorbox{ModelBlue}{white}{\parbox{0.90\columnwidth}{\centering
\textbf{Explore SHARK: interactive model dashboard}\\[2pt]
\projecturl}}
\end{center}
The anonymous demo visualizes the model-predicted workspace
and motion history; it is separate from the hardware controller.

\subsection{Identification and Model Selection}
\label{sec:identification}
\label{sec:model_evaluation}
The shared recording in Section~\ref{sec:shared_data} provides
the observed amplitudes
$\vect c_k^{\mathrm{obs}}
=[\alpha_k^{\mathrm{obs}},
\beta_{1,k}^{\mathrm{obs}},\ldots,
\beta_{6,k}^{\mathrm{obs}}]\trans$.

\textbf{Feature construction.}
To calculate the branch responses, we combine current cable position,
reversal position, and play memory into polynomial terms. For branch $b$,
write $x=x_k$, $r=r_k$, and $\vect h=\vect h_k^b$. A feature is one such
term, for example $x$, $xr$, or $p_\ell^2$. The feature vector is
\begin{equation}
\begin{aligned}
\vect\varphi_b\trans=\big[&
1,x,r,x-r,\vect h\trans,\\
&x^2,r^2,xr,(\vect h^{\odot2})\trans,
(x\vect h)\trans,(r\vect h)\trans,\\
&x^3,r^3,x^2r,xr^2,
(\vect h^{\odot3})\trans\big].
\end{aligned}
\label{eq:feature_library}
\end{equation}
Powers are elementwise, e.g.,
$\vect h^{\odot2}=[p_1^2,\ldots,p_{m_b}^2]\trans$.
The $11+5m_b$ entries give 51 loading features ($m_L=8$)
and 91 unloading features ($m_U=16$). Their play thresholds
are uniformly spaced over $[0,0.32]$ and $[0,0.48]$, respectively.

\textbf{Branch responses.}
A weighted combination of features predicts the seven amplitudes.
Each feature is standardized as
$z_{b,k,j}=(\varphi_{b,k,j}-\mu_{b,j})/\sigma_{b,j}$,
where $\mu_{b,j}$ and $\sigma_{b,j}$ are its mean and standard deviation
over the branch's training samples; a deviation below $10^{-10}$ is
replaced by one. Let $\bar{\vect c}_b$ be the mean observed amplitudes
and $\mathcal T_b$ the training-sample set. The weight matrix is
\begin{equation}
\begin{aligned}
W_b=\arg\min_W\bigg\{&
\sum_{k\in\mathcal T_b}
\big\|\vect c_k^{\mathrm{obs}}-\bar{\vect c}_b
-W\trans\vect z_{b,k}\big\|_2^2\\
&+\lambda_b\|W\|_F^2\bigg\}.
\end{aligned}
\label{eq:branch_ridge}
\end{equation}
The first term reduces amplitude error; the second penalizes the
sum of squared weights, with $\lambda_L=1.0$ and $\lambda_U=0.3$.
The branch responses are
$\vect c_{b,k}^{\mathrm{eq}}=\bar{\vect c}_b+W_b\trans\vect z_{b,k}$;
reversal transport is applied afterward.
The selected $(\tau_{\alpha,b},\tau_{\beta,b},p_b)$ are
$(0.04,0.08,0.75)$ for loading and $(0.08,0.04,1.50)$ for unloading,
with $p_{\alpha,b}=p_{\beta,b}=p_b$.
Feature statistics, weights, and transport parameters remain fixed online.

\textbf{Model selection.}
We leave out one complete motion segment at a time when constructing
the patterns and response functions. Prediction starts from the reference
with zero amplitudes and initial play states, then replays the earlier
segments before evaluating the omitted segment.
Six additional patterns are retained for compact shape reconstruction:
tip reconstruction RMSE decreases from $1.078$ to $0.640\,\mathrm{mm}$
with five versus six patterns, and to $0.632\,\mathrm{mm}$ with seven.
These reconstruction errors measure representation capacity, not
cable-history prediction. The segment-wise comparisons guide transport
selection, so Table~\ref{tab:offline8} reports model-selection performance.
Deployment uses the complete identification recording to determine the
final model and starts from the conditioned state.
Unlike deployment's pre-motion switch, recorded-segment evaluation anchors
the reversal at the first sample of the new segment, retaining amplitudes
from the preceding segment.

For $N$ scored frames, the Euclidean tip error and its summary metrics are

\begin{equation}
\begin{aligned}
 e_k&=\|\widehat{\vect r}_{24,k}-\vect r^{\mathrm{obs}}_{24,k}\|_2,\\
 \mathrm{MAE}_{\mathrm{tip}}&=\frac1N\sum_{k=1}^{N}e_k,\qquad
 \mathrm{RMSE}_{\mathrm{tip}}=\sqrt{\frac1N\sum_{k=1}^{N}e_k^2}.
\end{aligned}
 \label{eq:metrics8}
\end{equation}
MAE is the average tip distance; RMSE is the square root of the average
squared distance. P95 is the 95th percentile: 95\% of the scored tip
errors are no larger than this value.
Body RMSE in this phase compares all 25 corresponding body nodes,
including the fixed base:
\begin{equation}
 \mathrm{RMSE}_{\mathrm{body}}=
 \sqrt{\frac{1}{25N}\sum_{k=1}^{N}\sum_{i=0}^{24}
 \|\widehat{\vect r}_{i,k}-\vect r^{\mathrm{obs}}_{i,k}\|_2^2}.
 \label{eq:model_body_rmse}
\end{equation}
Table~\ref{tab:offline8} pools the errors from the omitted segments;
combined tip and body RMSE are $6.64\,\mathrm{mm}$ and $5.36\,\mathrm{mm}$.

\begin{table}[t]
 \centering\small
 \caption{Model-selection errors [mm]. MAE and P95 refer to tip error.}
 \label{tab:offline8}
 \setlength{\tabcolsep}{3.5pt}
 \begin{tabular}{@{}lrrrr@{}}
 \toprule
 Phase & MAE & P95 & Tip RMSE & Body RMSE\\
 \midrule
 Loading & 6.74 & 15.75 & 8.04 & 6.15\\
 Unloading & 3.65 & 8.59 & 4.84 & 4.42\\
 Combined & 5.20 & 13.84 & \textbf{6.64} & \textbf{5.36}\\
 \bottomrule
 \end{tabular}
\end{table}

\section{Experiments and Results}
\label{sec:experiments}
\begingroup
\let\sharkgraphics\includegraphics
\renewcommand{\includegraphics}[2][]{\sharkgraphics[width=0.90\textwidth]{#2}}
\subsection{Dashboard and Execution Protocol}
\label{sec:hardware_protocol}

Our experimental dashboard combines initialization, target entry, planning,
execution, and recording (Fig.~\ref{fig:apparatus}). Operators select cable
sequences or tip targets, inspect predictions, run, pause, and continue
from retained memory. Figure~\ref{fig:robot}(a) shows the experimental setup.

\begin{figure*}[!t]
 \centering
 \includegraphics[width=\textwidth]{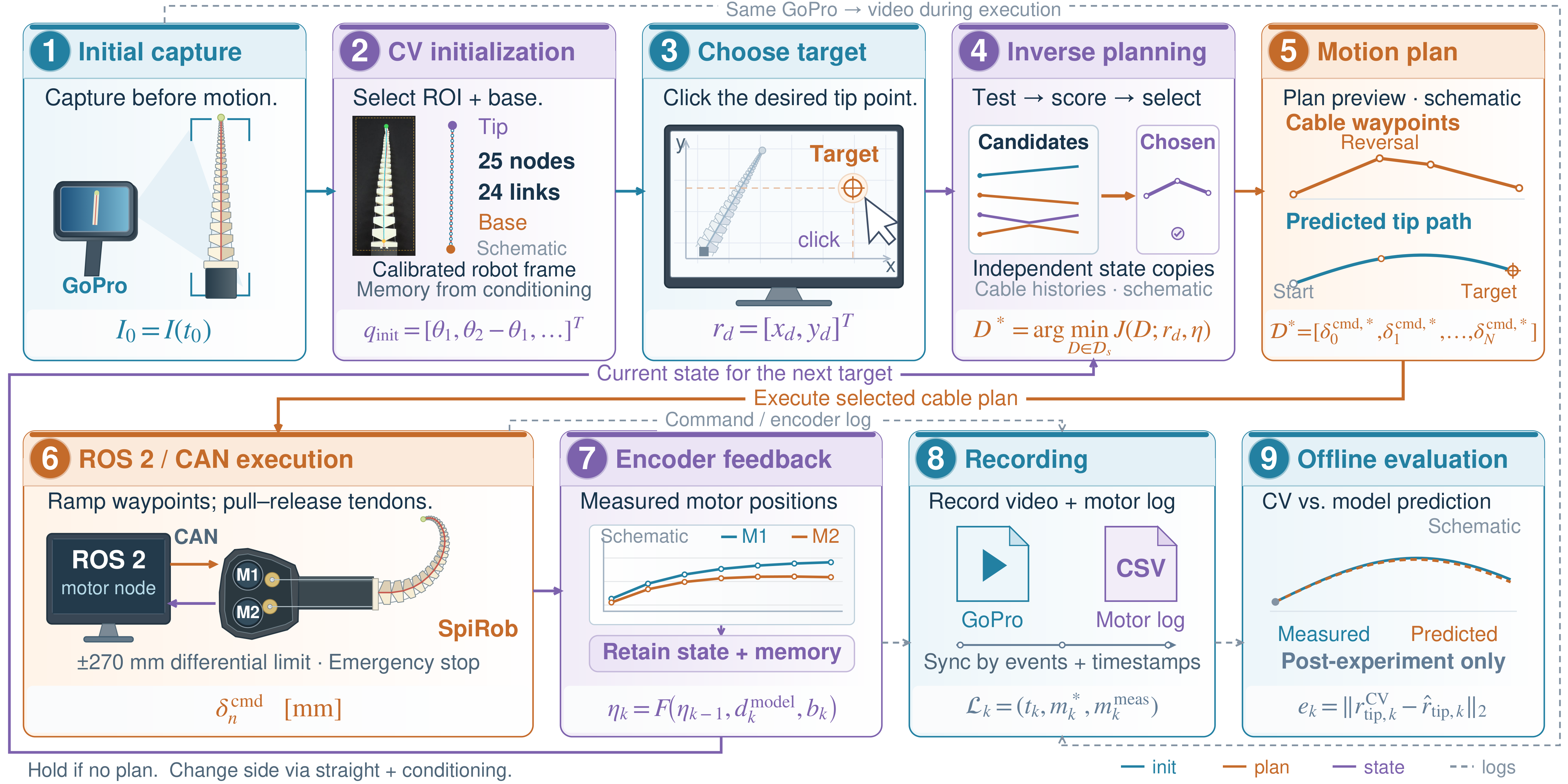}
 \caption{Experimental workflow: initial photograph, body-shape extraction,
 target selection, inverse planning, robot execution, and synchronized
 video and motor recording. The diagram's waypoint labels $d_n$ denote
 relative cable commands $\delta_n^{\mathrm{cmd}}$.}
 \label{fig:apparatus}
\end{figure*}

\textbf{Initialize.} Before recording, the operator takes a GoPro photograph
and marks the robot region, base, and tip. Vision extracts the body curve
and samples it at 25 nodes to obtain 24 link orientations and joint
coordinates. Encoder zero and conditioned memory complete the initial state.

\textbf{Plan, execute, and record.} For I1 and I2, the operator clicks a tip
target or enters its coordinates. Inverse planning produces cable waypoints
and a predicted tip path from the current state. R1--R6 and L1--L4 instead
use prescribed cable waypoints. A ROS~2 node sends commands to the robot
through CAN while monitoring encoder feedback. GoPro video and CSV logs
of commands, predictions, and encoder readings are recorded together and
synchronized by events and timestamps.

\textbf{Evaluate.} For each recording, we obtain the predicted trajectory from the model and extract the robot's observed trajectory from the video using computer vision. We compare the predicted and observed tip positions and body curves at corresponding timestamps to calculate tip RMSE, MAE, NRMSE, and Body RMSE.
\subsection{Right- and Left-Side Motion Tests}

\begin{table*}[t]
\centering
\caption{Prescribed right- and left-side differential-cable command programs.
All waypoint values are in millimetres; zero is the encoder-referenced
straight command.}
\label{tab:hardware_programs}
\footnotesize
\setlength{\tabcolsep}{4pt}
\renewcommand{\arraystretch}{1.10}
\begin{tabular}{@{}lp{0.415\textwidth}lp{0.415\textwidth}@{}}
\toprule
Test & Right-side waypoints & Test & Left-side waypoints\\
\midrule
R1 & $0,220,180,270,30,270,0$
   & L1 & $0,-220,-180,-270,-30,-270,0$\\
R2 & $0,30,0,30,0$
   & L2 & $0,-30,0,-30,0$\\
R3 & $0,270,0,270,0$
   & L3 & $0,-270,0,-270,0$\\
R4 & $0,50,100,80,40,200,250,200,$\newline
     $100,180,80,40,220,270,0$
   & L4 & $0,-50,-100,-150,-200,-240,$\newline
          $-200,-150,-100,-50,0$\\
R5 & $0,250,20,260,10,270,0$ & & \\
R6 & $0,50,100,150,200,240,200,$\newline
     $150,100,50,0$ & & \\
\bottomrule
\end{tabular}
\end{table*}

Table~\ref{tab:hardware_programs} lists all ten prescribed programs. R1 tests
partial unloading within large excursions; R2 repeats small
$30\,\mathrm{mm}$ loops; and R3 repeats the full $270\,\mathrm{mm}$ range.
R4 combines intermediate stops and irregular reversals, R5 alternates between
near-extreme commands, and R6 steps gradually through loading and unloading.
L1--L4 mirror R1, R2, R3, and R6, respectively, to test the opposite bending
direction. Waypoints are cable commands, not equally spaced times or desired
Cartesian paths.

\subsection{Instantaneous Real-Robot Target Reaching}

I1 and I2 test online inverse planning: the operator selects a new Cartesian
target by clicking or entering coordinates, and the robot executes the
resulting plan from its current state. Each program contains five on-demand
moves combining left- and right-side motion. Across the ten target-reaching
moves, the mean final tip-to-target error was 14.02~mm.

\endgroup
\begingroup
\def\samepage{}
\def\endsamepage{}
\predisplaypenalty=0
\let\sharkgraphics\includegraphics
\renewcommand{\includegraphics}[2][]{\sharkgraphics[width=0.95\textwidth]{#2}}
\subsection{Tip and Body Results}
\label{sec:hardware_results}

\begin{figure*}[!t]
 \centering
 \includegraphics[width=\textwidth]{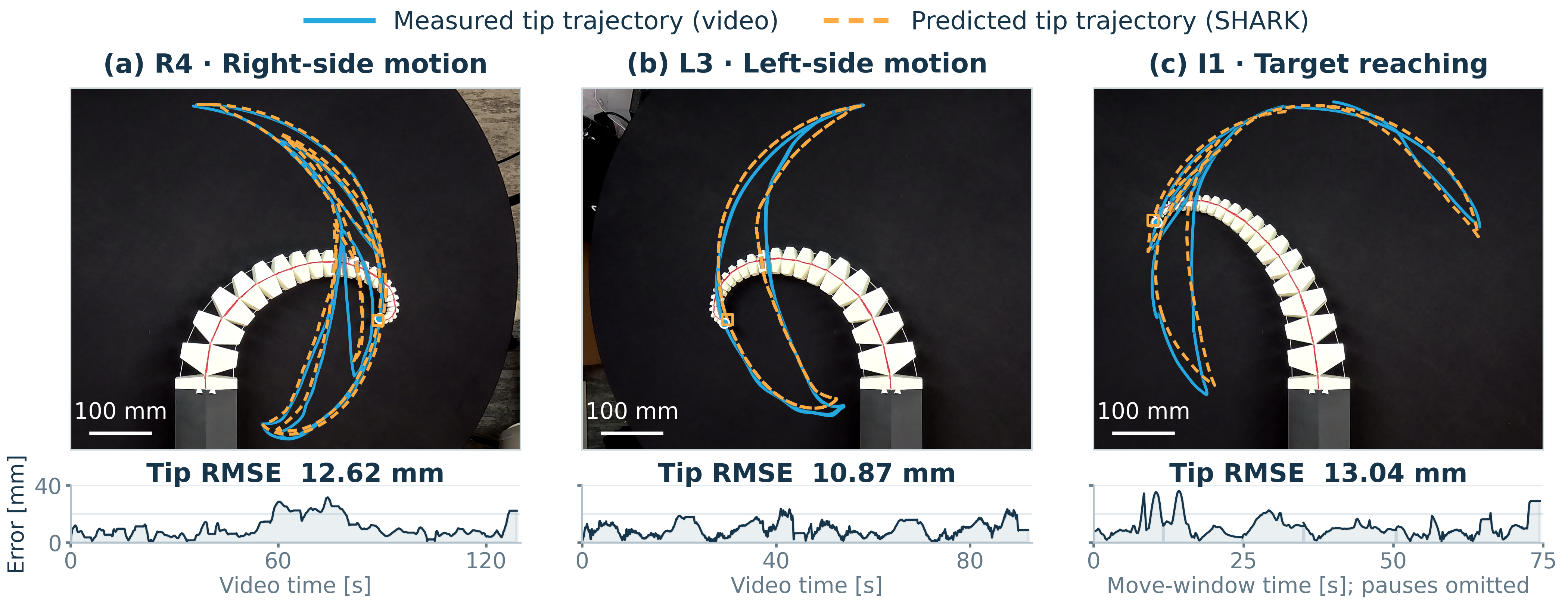}
 \caption{Video-extracted and model-predicted tip trajectories for R4, L3,
 and I1, with synchronized tip errors below. I1 concatenates movement
 windows; waiting intervals are omitted.}
 \label{fig:hardware_results_updated}
\end{figure*}

We evaluate the complete tip trajectories, not only their final positions,
by comparing video-extracted and predicted tips at corresponding timestamps.
MAE and RMSE follow \eqref{eq:metrics8};
$\mathrm{NRMSE}_{L}=100\,\mathrm{RMSE}_{\mathrm{tip}}/L$,
with $L=464.08\,\mathrm{mm}$. Across all twelve records
(Table~\ref{tab:hardware_errors}), tip RMSE is
$7.90$--$15.07\,\mathrm{mm}$, MAE is $6.98$--$12.60\,\mathrm{mm}$,
and NRMSE is $1.70$--$3.25\%$.

\begin{table}[!t]
 \centering\small
 \caption{Robot trajectory errors for ten prescribed programs and two
 target-reaching records. Tip RMSE, tip MAE, and Body RMSE are in
 millimetres; NRMSE is in percent.}
 \label{tab:hardware_errors}
 \setlength{\tabcolsep}{3.5pt}
 \begin{tabular}{@{}lrrrr@{}}
 \toprule
 Test & Tip RMSE & Tip MAE & NRMSE & Body RMSE\\
 \midrule
 R1 & 7.90 & 6.98 & 1.70 & 11.96\\
 R2 & 8.15 & 7.57 & 1.76 & 10.00\\
 R3 & 10.33 & 9.08 & 2.23 & 13.77\\
 R4 & 12.62 & 10.42 & 2.72 & 15.24\\
 R5 & 12.55 & 10.33 & 2.70 & 14.86\\
 R6 & 12.62 & 11.04 & 2.72 & 17.34\\
 \midrule
 L1 & 10.14 & 8.57 & 2.18 & 19.04\\
 L2 & 8.94 & 8.02 & 1.93 & 15.57\\
 L3 & 10.87 & 9.58 & 2.34 & 19.10\\
 L4 & 14.24 & 11.43 & 3.07 & 22.12\\
 \midrule
 I1 & 13.04 & 10.89 & 2.81 & 17.82\\
 I2 & 15.07 & 12.60 & 3.25 & 18.35\\
 \bottomrule
 \end{tabular}
\end{table}

\begin{samepage}
To assess the whole body, let $\widehat{\vect C}_k(s)$ and
$\vect C_k^{\mathrm{CV}}(s)$ denote the predicted and video-extracted
centerlines, each parameterized by normalized arc length $s\in[0,1]$.
The mean squared body error per sample and the overall Body RMSE are
\begin{equation}
\begin{aligned}
 E_{B,k}&=\int_0^1
 \|\widehat{\vect C}_k(s)-\vect C_k^{\mathrm{CV}}(s)\|_2^2\,ds,\\
 \mathrm{RMSE}_{\mathrm{body}}&=
 \sqrt{\frac1{N_B}\sum_{k\in\mathcal B}E_{B,k}}.
\end{aligned}
\label{eq:body_error}
\end{equation}
\end{samepage}
Here $\mathcal B$ contains $N_B$ evaluated body samples.
The exact piecewise-linear integral compares corresponding arc-length
positions rather than nearest neighbors. It differs from the 25-node
model-selection statistic. Hardware Body RMSE is
$10.00$--$22.12\,\mathrm{mm}$.

Figure~\ref{fig:hardware_results_updated} shows irregular right-side motion
(R4), repeated left-side motion (L3), and target reaching (I1).

\endgroup

\FloatBarrier

\section{Conclusion}
\label{sec:conclusion}

SHARK combines elastic bending, six shape adjustments, and reversal memory
for prediction and inverse planning. Model-selection tip and body RMSE
are $6.64\,\mathrm{mm}$ and $5.36\,\mathrm{mm}$, respectively.
The twelve hardware records give $7.90$--$15.07\,\mathrm{mm}$ tip RMSE
and $10.00$--$22.12\,\mathrm{mm}$ body RMSE for the reported trajectory
comparisons. Online updates use actuation feedback; video is evaluated
afterward. Future work will investigate different motion speeds and
obstacle avoidance during trajectory planning.

\bibliographystyle{IEEEtran}
\bibliography{references}

@article{wang2025spirobs,
  author  = {Zhanchi Wang and Nikolaos M. Freris and Xi Wei},
  title   = {{SpiRobs}: Logarithmic Spiral-Shaped Robots for Versatile Grasping Across Scales},
  journal = {Device},
  volume  = {3},
  number  = {4},
  pages   = {100646},
  year    = {2025},
  doi     = {10.1016/j.device.2024.100646}
}

@article{webster2010design,
  author  = {Webster, III, Robert J. and Bryan A. Jones},
  title   = {Design and Kinematic Modeling of Constant Curvature Continuum Robots: A Review},
  journal = {Int. J. Robot. Res.},
  volume  = {29},
  number  = {13},
  pages   = {1661--1683},
  year    = {2010},
  doi     = {10.1177/0278364910368147}
}

@article{camarillo2008mechanics,
  author  = {David B. Camarillo and Christopher F. Milne and Christopher R. Carlson and Michael R. Zinn and J. Kenneth Salisbury},
  title   = {Mechanics Modeling of Tendon-Driven Continuum Manipulators},
  journal = {IEEE Trans. Robot.},
  volume  = {24},
  number  = {6},
  pages   = {1262--1273},
  year    = {2008},
  doi     = {10.1109/TRO.2008.2002311}
}

@article{rucker2011statics,
  author  = {David C. Rucker and Webster, III, Robert J.},
  title   = {Statics and Dynamics of Continuum Robots With General Tendon Routing and External Loading},
  journal = {IEEE Trans. Robot.},
  volume  = {27},
  number  = {6},
  pages   = {1033--1044},
  year    = {2011},
  doi     = {10.1109/TRO.2011.2160469}
}

@article{chirikjian1994modal,
  author  = {Gregory S. Chirikjian and Joel W. Burdick},
  title   = {A Modal Approach to Hyper-Redundant Manipulator Kinematics},
  journal = {IEEE Trans. Robot. Autom.},
  volume  = {10},
  number  = {3},
  pages   = {343--354},
  year    = {1994},
  doi     = {10.1109/70.294209}
}

@article{dellasantina2020polynomial,
  author  = {Della Santina, Cosimo and Rus, Daniela},
  title   = {Control Oriented Modeling of Soft Robots: The Polynomial Curvature Case},
  journal = {IEEE Robot. Autom. Lett.},
  volume  = {5},
  number  = {2},
  pages   = {290--298},
  year    = {2020},
  doi     = {10.1109/LRA.2019.2955936}
}

@article{goury2018fast,
  author  = {Olivier Goury and Christian Duriez},
  title   = {Fast, Generic, and Reliable Control and Simulation of Soft Robots Using Model Order Reduction},
  journal = {IEEE Trans. Robot.},
  volume  = {34},
  number  = {6},
  pages   = {1565--1576},
  year    = {2018},
  doi     = {10.1109/TRO.2018.2861900}
}

@article{sadati2023overview,
  author  = {S. M. H. Sadati and S. Elnaz Naghibi and Lyndon da Cruz and Christos Bergeles},
  title   = {Reduced Order Modeling and Model Order Reduction for Continuum Manipulators: An Overview},
  journal = {Front. Robot. AI},
  volume  = {10},
  pages   = {1094114},
  year    = {2023},
  doi     = {10.3389/frobt.2023.1094114}
}

@article{rao2021benchmark,
  author  = {Priyanka Rao and Quentin Peyron and Sven Lilge and Jessica Burgner-Kahrs},
  title   = {How to Model Tendon-Driven Continuum Robots and Benchmark Modelling Performance},
  journal = {Front. Robot. AI},
  volume  = {7},
  pages   = {630245},
  year    = {2021},
  doi     = {10.3389/frobt.2020.630245}
}

@article{renda2018discrete,
  author  = {Federico Renda and Fr\'ed\'eric Boyer and Jorge Dias and Lakmal Seneviratne},
  title   = {Discrete {Cosserat} Approach for Multisection Soft Manipulator Dynamics},
  journal = {IEEE Trans. Robot.},
  volume  = {34},
  number  = {6},
  pages   = {1518--1533},
  year    = {2018},
  doi     = {10.1109/TRO.2018.2868815}
}

@article{renda2022geometrically,
  author  = {Federico Renda and Costanza Armanini and Anup Mathew and Fr\'ed\'eric Boyer},
  title   = {Geometrically-Exact Inverse Kinematic Control of Soft Manipulators With General Threadlike Actuators' Routing},
  journal = {IEEE Robot. Autom. Lett.},
  volume  = {7},
  number  = {3},
  pages   = {7311--7318},
  year    = {2022},
  doi     = {10.1109/LRA.2022.3183248}
}

@article{qiu2025actuator,
  author  = {Ke Qiu and Hongye Zhang and Jingyu Zhang and Rong Xiong and Haojian Lu and Yue Wang},
  title   = {An Actuator Space Optimal Kinematic Path Tracking Framework for Tendon-Driven Continuum Robots: Theory, Algorithm and Validation},
  journal = {Int. J. Robot. Res.},
  volume  = {44},
  number  = {6},
  pages   = {1006--1034},
  year    = {2025},
  doi     = {10.1177/02783649241290525}
}

@article{kato2016tendon,
  author  = {Takahisa Kato and Ichiro Okumura and Hidekazu Kose and Kiyoshi Takagi and Nobuhiko Hata},
  title   = {Tendon-Driven Continuum Robot for Neuroendoscopy: Validation of Extended Kinematic Mapping for Hysteresis Operation},
  journal = {Int. J. Comput. Assist. Radiol. Surg.},
  volume  = {11},
  number  = {4},
  pages   = {589--602},
  year    = {2016},
  doi     = {10.1007/s11548-015-1310-2}
}

@article{yu2018hysteresis,
  author  = {Hong-Jian Yu and Wen-Long Yang and Zheng-Xin Yang and Wei Dong and Zhi-Jiang Du and Zhi-Yuan Yan},
  title   = {Hysteresis Analysis of a Notched Continuum Manipulator Driven by Tendon},
  journal = {Mech. Sci.},
  volume  = {9},
  pages   = {211--219},
  year    = {2018},
  doi     = {10.5194/ms-9-211-2018}
}

@article{cho2024accounting,
  author  = {Brian Y. Cho and Daniel S. Esser and Jordan Thompson and Bao Thach and Webster, III, Robert J. and Alan Kuntz},
  title   = {Accounting for Hysteresis in the Forward Kinematics of Nonlinearly-Routed Tendon-Driven Continuum Robots via a Learned Deep Decoder Network},
  journal = {IEEE Robot. Autom. Lett.},
  volume  = {9},
  number  = {11},
  pages   = {9263--9270},
  year    = {2024},
  doi     = {10.1109/LRA.2024.3455797}
}

@inproceedings{wang2024neural,
  author    = {Yuan Wang and Max McCandless and Abdulhamit Donder and Giovanni Pittiglio and Behnam Moradkhani and Yash Chitalia and Pierre E. Dupont},
  title     = {Using Neural Networks to Model Hysteretic Kinematics in Tendon-Actuated Continuum Robots},
  booktitle = {Proc. Int. Symp. Med. Robot. (ISMR)},
  pages     = {1--7},
  year      = {2024},
  doi       = {10.1109/ISMR63436.2024.10585775}
}

@article{yue2025extended,
  author  = {Yiyao Yue and Mojtaba Esfandiari and Pengyuan Du and Peter Gehlbach and Makoto Jinno and Adnan Munawar and Peter Kazanzides and Iulian Iordachita},
  title   = {An Extended Generalized {Prandtl--Ishlinskii} Hysteresis Model for {I2RIS} Robot},
  journal = {IFAC-PapersOnLine},
  volume  = {59},
  number  = {30},
  pages   = {323--328},
  year    = {2025},
  doi     = {10.1016/j.ifacol.2025.12.257}
}

@article{alsarraj2025unified,
  author  = {Ibrahim Alsarraj and Yuhao Wang and Abdalla Swikir and Cesare Stefanini and Dezhen Song and Zhanchi Wang and Ke Wu},
  title   = {A Unified Multi-Dynamics Framework for Perception-Oriented Modeling in Tendon-Driven Continuum Robots},
  journal = {IEEE Robot. Autom. Lett.},
  year    = {2026},
  volume  = {11},
  number  = {7},
  pages   = {8777--8784},
  doi     = {10.1109/LRA.2026.3701125}
}

@article{datta2026morphology,
  author  = {Partha Datta and Yi Jin and Wei Lin and C. Chase Cao},
  title   = {Morphology-Specific Closed-Loop Control of Logarithmic-Spiral Continuum Arms via Online {Jacobian} Error Compensation},
  journal = {arXiv preprint arXiv:2606.26188},
  year    = {2026}
}

@article{kuhnen2003modeling,
  author  = {Klaus Kuhnen},
  title   = {Modeling, Identification and Compensation of Complex Hysteretic Nonlinearities: A Modified {Prandtl--Ishlinskii} Approach},
  journal = {Eur. J. Control},
  volume  = {9},
  number  = {4},
  pages   = {407--418},
  year    = {2003},
  doi     = {10.3166/ejc.9.407-418}
}

@article{mathew2025reduced,
  author  = {Anup Teejo Mathew and Daniel Feliu-Talegon and Abdulaziz Y. Alkayas and Fr\'ed\'eric Boyer and Federico Renda},
  title   = {Reduced Order Modeling of Hybrid Soft--Rigid Robots Using Global, Local, and State-Dependent Strain Parameterization},
  journal = {Int. J. Robot. Res.},
  volume  = {44},
  number  = {1},
  pages   = {129--154},
  year    = {2025},
  doi     = {10.1177/02783649241262333}
}
\end{document}